\pdfoutput=1
\documentclass[10pt,twocolumn,letterpaper]{article}

\usepackage[pagenumbers]{cvpr}

\usepackage{cuted}
\usepackage{currfile}
\usepackage{caption}
\usepackage{microtype}
\usepackage{array}
\usepackage{booktabs}
\usepackage{xspace}

\newcommand{\paper}{Motion Atlas\xspace}
\newcommand{\metatron}{Metatron\xspace}
\newcommand{\bfmzero}{BFM-Zero\xspace}
\newcommand{\best}[1]{\textbf{#1}}

\definecolor{cvprblue}{rgb}{0.21,0.49,0.74}
\usepackage[breaklinks,colorlinks,allcolors=cvprblue]{hyperref}

\AtBeginDocument{
    \crefname{appendix}{App.}{Apps.}
    \Crefname{appendix}{Appendix}{Appendices}
}

\title{Motion Atlas: Zero-Shot Humanoid Control\\via Execution-Aware Graph Search}

\author{
Gao Zhu$^{1}$\thanks{Equal contribution.} \qquad
Weyl Lu$^{1}$\footnotemark[1] \qquad
Weijie Lai$^{1}$ \qquad
Yifan Xu$^{2}$ \qquad
Yubei Chen$^{1}$\\[2pt]
$^{1}$University of California, Davis \qquad $^{2}$Open Path AI Foundation
}

\begin{document}
\maketitle
\begin{strip}
\vspace*{-3.2em}
\centering
\includegraphics[width=\linewidth]{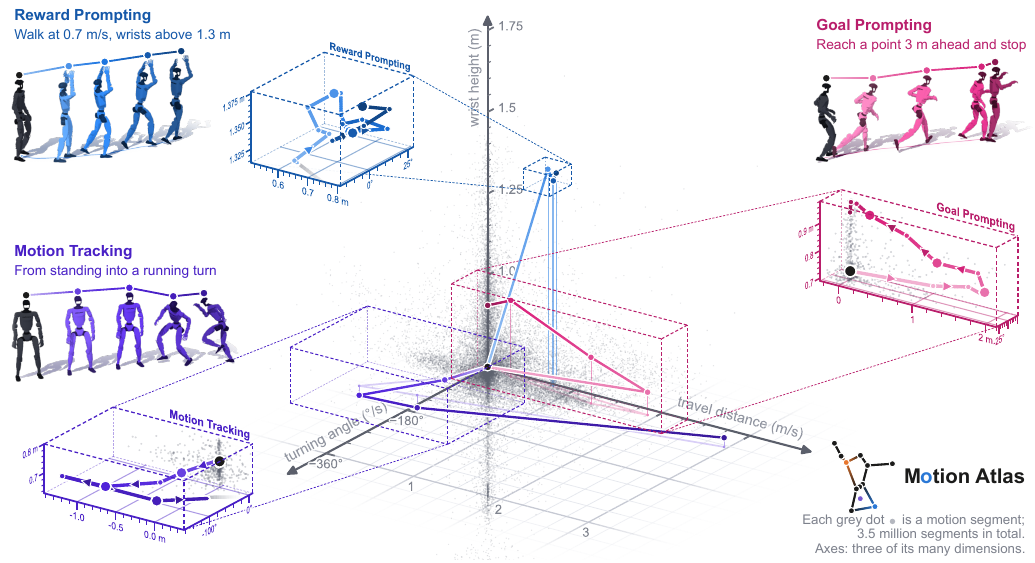}
\captionsetup{hypcap=false}
\captionof{figure}{\textbf{\paper turns a single task-free controller into a zero-shot generalist via test-time search.}
\emph{Center:} the motion atlas, projected onto travel distance, heading change and lower-wrist height. Grey dots are
recorded one-second segments positioned by their reference motion (30,000 of 3.5 million; prompts omitted).
Each task forms a trajectory starting from standing (black): colored beads mark executed states every 0.25\,s,
positioned by their realized one-second outcome, with matching-colored robot meshes illustrating key poses.
Rewards and goals use outcome search; target motions use paths through measured transitions (here: tracking).
Dashed boxes enlarge each trajectory; the violet return leg is offset slightly for visibility.}
\captionsetup{hypcap=true}
\label{fig:teaser}%
\vspace{-0.4em}
\end{strip}

\begin{abstract}
\paper enables zero-shot humanoid control by coupling a promptable controller with execution-aware search.
The controller is trained end to end on one GPU without distillation.
A command is not an outcome: tracking errors and switches require selecting commands by how they execute.
Our atlas predicts one-second outcomes from the current state and calibrates transition risk across human motions.
At test time, search scores predicted outcomes for new rewards and goals, while graph search plans reliable paths to target motions.
\paper outperforms the behavior foundation model \bfmzero on its paper-specified rewards (89\% vs.\ 69\% for its best latents) and exceeds four-expert distilled \metatron in wrist reaching and push robustness.
Execution prediction raises locomotion-and-reaching return $4.1\times$ and floor recovery to 68--91\%, while risk-calibrated planning cuts transition failures $4.7\times$.
Qualitative Unitree G1 deployment demonstrates the interface on hardware.
\end{abstract}

\section{Introduction}
\label{sec:intro}

A humanoid robot should execute new motions, body targets, joystick commands and rewards without being retrained
for each task. Promptable controllers follow partial motion commands, or \emph{prompts}~\cite{maskedmimic}.
\metatron~\cite{metatron} learns this interface by distilling four experts for tracking, recovery and scene interaction.
Behavior foundation models instead infer a task latent from a reward~\cite{fb,fbcpr}, as demonstrated on humanoids by
\bfmzero~\cite{bfmzero}.

\paper couples an end-to-end promptable controller with search over predicted execution outcomes.
Trained end to end on a single GPU in eight hours without expert distillation, our controller executes full-body
references, sparse keyframes and partial velocity goals.
However, nominal commands do not fully specify the resulting motion: the controller can under-reach a wrist target
or fall when switching references. Any high-level selector must account for this command--execution gap.
We measure and index the controller's behavior in a \emph{motion atlas} (\cref{fig:teaser}). Its one-second motion
segments and parametric prompts are annotated with empirical transition outcomes and a learned \emph{execution model}
that predicts the next second of body-level motion from the current state.

Every 0.5\,s, search selects the entry whose predicted execution scores highest under the requested reward or goal.
A target motion is reached by planning through transitions with calibrated success probabilities.
New tasks require no controller retraining or task-latent inference. Our contributions are:
\begin{itemize}[leftmargin=*,itemsep=3pt,topsep=3pt]
\item \textbf{End-to-end promptable control outperforms \metatron without expert distillation.}
A two-phase prompt-masking curriculum with analytic policy gradients trains one unified policy in eight single-GPU hours.
It achieves 100\% wrist-reaching success versus 93\% for \metatron (\cref{sec:exp:prompt}). Under 1000\,N pushes
while walking, it remains upright throughout 88\% of episodes, versus 0\% for \metatron (\cref{tab:metatron}).
\item \textbf{Searching predicted outcomes bridges the command--execution gap.}
The atlas combines 3.5 million segments, 544 prompts, a one-second execution model and 2.41 million measured
transitions. Outcome search raises combined walking-and-reaching return from 0.17 to 0.70
($4.1\times$; \cref{tab:reward}), where return is the mean per-step reward in $[0,1]$. Floor recovery rises from
at most 24\% to 68--91\% (\cref{sec:exp:prompt}).
Risk-calibrated planning raises transition success from 74.0\% to 94.5\%, reducing failures by $4.7\times$
(\cref{tab:graph}).
\item \textbf{Zero-shot reward search outperforms \bfmzero.}
On its 16 paper-specified tasks, search reaches 0.89 return versus 0.69 for the best of its ten inferred latents per
task, and 0.80 versus 0.58 under pushes. The mean over its ten latents is 0.61 and 0.51,
respectively. The same search supports nonlinear rewards, time-varying schedules and world-frame
goals without retraining (\cref{sec:exp:reward}).
\end{itemize}
Qualitative Unitree G1 deployment demonstrates the controller and atlas interface on hardware (\cref{sec:real}).

\begin{figure*}[t]
\centering
\includegraphics[width=\linewidth]{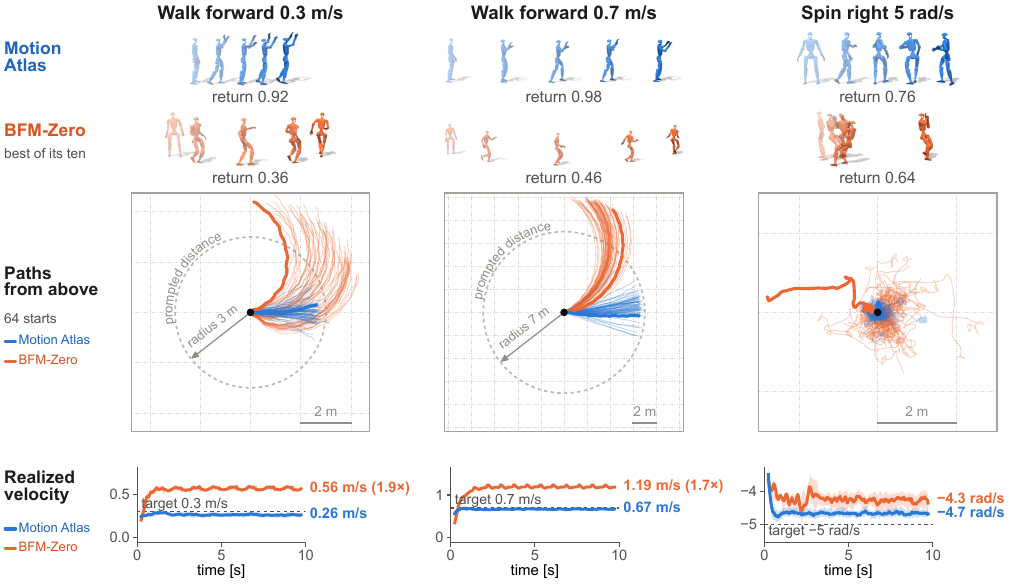}
\caption{\textbf{\bfmzero's best latents walk at 1.7--1.9 times the asked speed; \paper keeps to it.} One reward task
per column; \bfmzero uses the best of the task's ten latents.
\emph{Top two rows:} the episode closest to each method's median return, poses every 2.5\,s;
ours is replayed with the randomization of training, and robots that stay in place are laid out side by side.
\emph{Third row:} the pelvis paths of all 64 starts from above, each in the frame of its start, heading to the right, on a 2\,m grid;
the dashed circle is the prompted distance, the asked speed times 10\,s. \emph{Bottom row:} the quantity the reward asks
for, median and quartiles over the starts;
the number beside each line is its settled level.
Where a reward leaves the arms free, the search often raises them.}
\label{fig:rewards}
\end{figure*}

\section{Related Work}
\label{sec:related}

\paragraph{Tracking and promptable controllers.}
Reinforcement learning tracks motion-capture references~\cite{deepmimic,amp,ase,calm,phc,pulse,amass,lafan,bonesseed}
and supports real-humanoid teleoperation and agile skills~\cite{omnih2o,humanplus,exbody2,twist,asap,kungfubot,gmt,sonic,beyondmimic}.
MaskedMimic~\cite{maskedmimic} unifies control as inpainting of masked motion goals, distilled from a tracking expert,
and later controllers distill several command modes or generative models into one
policy~\cite{hover,gpc}.
\metatron~\cite{metatron} brings the masked-goal interface to a real humanoid by distilling four frozen experts: two
trackers, a recovery policy and a scene-interaction policy. Programs supply its task prompts.
Ours exposes the same interface but is a single policy trained end to end with
$\nabla$Mimic~\cite{nablamimic} and $\nabla$PO~\cite{nablapo}, which take analytic policy gradients~\cite{brax,shac,ahac} from a differentiable
MuJoCo-based simulator~\cite{mujoco,nablaengine}; SuperMimic~\cite{supermimic} obtains them from a learned world model.
Learned command spaces include emergent action representations~\cite{sear}, coarse-to-fine motion tokens~\cite{motionpyramid} and, concurrently, spectral skills~\cite{spectralskills}; our search instead selects explicit motion segments and prompts.

\paragraph{Behavior foundation models.}
Successor features~\cite{successorrep,successorfeatures} make a policy's value linear in reward weights, and
unsupervised skill discovery learns behaviors before any task is given~\cite{dads}.
Forward-backward representations~\cite{fb,zeroshotrl} learn policies for all rewards in a reward-free phase;
FB-CPR~\cite{fbcpr} regularizes them toward human motion, \bfmzero~\cite{bfmzero} deploys such a model on a real G1,
and the direction is being scaled further~\cite{scalingbfm}.
Our controller is trained independently of downstream task rewards, which are evaluated explicitly during test-time search.

\paragraph{Planning over a fixed controller.}
Motion graphs~\cite{motiongraphs} and motion matching~\cite{learnedmm} select kinematic motion from a library,
DReCon~\cite{drecon} executes matched clips with a physics-based tracker, and generative
models~\cite{mdm,motionbricks} are closed in a loop with a tracker~\cite{closd,sonic}.
Our kinematic-search ablation tests selection based on reference motion without predicting tracking errors.
Diffusion policies trained on tracker rollouts~\cite{pdp,diffusecloc,beyondmimic} account for execution inside the
generator.
Planning over temporally extended actions~\cite{options} with a model of their outcomes has precedents over discovered
skills~\cite{dads}, generated humanoid trajectories~\cite{hgap} and learned
dynamics~\cite{tdmpc2,mosim}.
We apply this principle to explicit motion prompts, predicting one-second body-level outcomes for reward evaluation.
Control graphs~\cite{sok2007,controlgraphs,controlfragments} already validate transitions on the simulated
controller. We use these measurements to calibrate transition risk for graph planning.

\begin{table}[t]
\centering
\small
\setlength{\tabcolsep}{3pt}
\begin{tabular}{@{}>{\raggedright\arraybackslash}p{0.30\linewidth}>{\raggedright\arraybackslash}p{0.27\linewidth}>{\raggedright\arraybackslash}p{0.36\linewidth}@{}}
\toprule
Method & Controller training & Task selection \\
\midrule
\metatron~\cite{metatron} & Four-expert distillation & Partial motion prompts \\
\bfmzero~\cite{bfmzero} & Forward-backward learning & Reward-inferred latent \\
DReCon / motion matching~\cite{drecon,learnedmm} & Tracking / kinematic synthesis & Reference-motion matching \\
\mbox{SuperMimic} / \mbox{BeyondMimic}~\cite{supermimic,beyondmimic} & Motion tracking & Supplied reference or generator \\
\paper & End-to-end prompt masking & Predicted outcomes / calibrated transitions \\
\bottomrule
\end{tabular}
\caption*{\textbf{Method overview.} Controller training and task selection are separate design choices.}
\end{table}

\section{Method}
\label{sec:method}

\label{sec:method:overview}
\paper combines a frozen promptable controller $\pi$ with an atlas $\mathcal{A}$ of motion segments, parametric
prompts and execution annotations (\cref{fig:teaser}). Rewards and goals select candidates by predicted one-second
outcomes (\cref{eq:search}); target motions use shortest paths through measured transitions (\cref{eq:risk}).

\subsection{End-to-end promptable control}
\label{sec:method:controller}

The controller maps proprioception and motion prompts to joint targets. Prompts can specify full-body references,
sparse future keyframes for the torso, wrists and ankles, or partial goals such as planar velocity. Keyframes
include arrival times and per-body visibility masks in world or heading coordinates, following the interface of
MaskedMimic and \metatron~\cite{maskedmimic,metatron}.

We train a single policy end to end using $\nabla$Mimic~\cite{nablamimic} and $\nabla$PO~\cite{nablapo}, which improve the policy on short
rollouts with a terminal value through analytic gradients from a differentiable simulator~\cite{nablaengine} (see also~\cite{supermimic}).
The tracking reward uses the terms of BeyondMimic~\cite{beyondmimic}.

\paragraph{Curriculum prompt masking.}
The first phase trains a tracker on full references. The second introduces masked episodes, increasing their
share to 60\%. In these episodes, the full reference $m_{\mathrm{ref}}$ is hidden from the policy, while world-frame
keyframes $m_{\mathrm{w}}$, heading-frame keyframes $m_{\mathrm{h}}$ and velocity goals $m_{\mathrm{v}}$ are each exposed
with probability 0.5. The reward combines hidden-reference tracking with the visible goals:
\begin{equation}
\begin{aligned}
R_{\mathrm{mask}} ={}& w_{\mathrm{ref}} R_{\mathrm{track}}(s_t,m_{\mathrm{ref}}) \\
 &+ \mathbb{I}_{\mathrm{key}} R_{\mathrm{arrive}}(s_t,m_{\mathrm{w}},m_{\mathrm{h}}) \\
 &+ \mathbb{I}_{\mathrm{vel}} R_{\mathrm{vel}}(s_t,m_{\mathrm{v}}).
\end{aligned}
\label{eq:mask}
\end{equation}
Here the indicators activate the exposed goal terms, arrival is evaluated only on visible keyframes, and
$w_{\mathrm{ref}}$ decreases from 0.6 to 0.05 as the prompt becomes sparser. Masked episodes also include horizontal
torso pushes of up to 1000\,N for 100\,ms every 1--3\,s.
All training targets derive from recorded human motion. Downstream task rewards are introduced only at test time.
Each phase takes four hours on one NVIDIA B200 GPU using this gradient-based training recipe~\cite{nablamimic,nablapo,supermimic}.
\metatron reports 20 student-training GPUs plus four experts, with no duration~\cite{metatron}. Training details and
early-training ablations are in \cref{sec:supp:controller}.

\subsection{Motion atlas and execution prediction}
\label{sec:method:atlas}

The atlas contains two entry types:
\begin{itemize}[leftmargin=*,itemsep=2pt,topsep=3pt]
\item \textbf{Motion segments:} 3.5 million overlapping one-second pieces of a library of human motion retargeted to the robot: 133{,}756 clips
(271 hours) of BONES-SEED~\cite{bonesseed} after filtering. They are issued as full references.
\item \textbf{Parametric prompts:} partial goals with no reference motion. Thirteen
parameters give a planar velocity, a yaw rate, a change of torso height, a hand mode (free, or wrist targets in the
robot's heading frame or in the world frame) and a target for each wrist.
\end{itemize}
We use a fixed set of 544 prompts, combining 32 lower-body commands (standing, walking and running in four directions,
spinning, three crouch depths) with 17 hand commands. The set was chosen by hand with the reward tasks in view;
prompts drawn at random at every decision give the same return (\cref{sec:exp:ablation}).
Because the controller systematically under-reaches high targets, the set includes hand commands above nominal task
heights. We annotate atlas entries with measured transition outcomes and predicted trajectories.

\paragraph{Measured transitions.}
A frame graph over 1{,}972 clips links nearest neighbors in pose, velocity and contact features, yielding
2.41 million candidate jumps. We execute each jump in simulation: 1\,s on the source, then 1.5\,s on the target.
Success requires no termination and a final 0.5\,s body error within 3\,cm of uninterrupted target tracking.
The full-library graph contains 56 million candidate jumps. A monotone pose-distance calibration fitted to the
measured jumps predicts their success, with AUC 0.95 on held-out clips.

\paragraph{Execution model.}
An execution model predicts the body-level trajectory produced by a candidate $c$ from the current state $s_t$:
\begin{equation}
\hat{y}_{1:10}=f_\theta(s_t,c)\in\mathbb{R}^{10\times31}.
\label{eq:execution}
\end{equation}
Each bin spans 0.1\,s and includes pelvis velocity, yaw rate, height and tilt, displacement and heading change,
wrist and ankle positions, joint power, contacts and a flag for being down. The state contains proprioception,
the previous action and body positions relative to the pelvis.
The model predicts the whole window in one pass instead of rolling a one-step model forward, whose errors
accumulate over long rollouts~\cite{myopicwm,smallworlds}.
Two four-layer perceptrons are trained by regression on controller rollouts, without task rewards. The segment
model receives ten bins of reference descriptors and uses 978{,}107 one-second windows from off-reference states.
The prompt model receives the 13 prompt parameters and uses 586{,}631 windows under random prompts.
Annotating the atlas costs about four more GPU-hours.

\subsection{Search: tasks at test time}
\label{sec:method:search}

A reward $r(y)$ is any function of body-level outcomes; it does not have to be linear in features.
Every 0.5\,s we score a set of candidates $c$---either the 544 parametric prompts or 128 motion segments---and choose
\begin{equation}
    c^\star = \arg\max_{c}\; \sum_{k=1}^{10} \gamma^{k-1}\, r(\hat{y}_k), \qquad \hat{y} = f_\theta(s_t, c),
    \label{eq:search}
\end{equation}
where $\hat{y}_k$ is the $k$-th predicted bin and $\gamma = 0.90$ per bin. No handcrafted transition penalty is
needed: $f_\theta(s_t,c)$ is conditioned on the current state and directly predicts the post-switch trajectory.
Segment candidates comprise the current continuation, pose-nearest neighbors and random samples among high-scoring
references. World-frame goals score predicted displacement or heading relative to the current pose.
A batched decision for 1{,}600 episodes costs about 0.1\,s on one GPU.

Two ablations isolate execution prediction. \emph{Kinematic search} scores the reference motion itself, as in
motion matching with a tracker~\cite{drecon}, with a pose-mismatch penalty $0.1\,d_{\mathrm{pose}}(s_t,c)$.
\emph{Nominal scoring} treats a parametric prompt's commanded quantities as the outcome.

\paragraph{Risk-calibrated transition cost.}
A target motion is reached along a shortest path $\mathcal{P}$ through the measured-transition graph, minimizing
accumulated risk and duration:
\begin{equation}
\begin{aligned}
\mathcal{J}(\mathcal{P}) &= \sum_{e\in\mathcal{P}}\left[-\log\hat{p}_{\mathrm{succ}}(e)+\beta\tau(e)\right], \\
\hat{p}_{\mathrm{succ}}(e) &= \sigma\!\left(\alpha_0-\alpha_1 d_{\mathrm{feat}}(e)\right).
\end{aligned}
\label{eq:risk}
\end{equation}
Here $\tau(e)$ is duration, $\beta=0.05$ per second, $\sigma$ is the logistic sigmoid, and $(\alpha_0,\alpha_1)$ are
fitted to measured jump outcomes. Continuations have unit success probability. The per-edge ablation uses each edge's own outcome
(\cref{tab:graph}). The full-library graph uses the monotone pose-distance calibration of \cref{sec:method:atlas}.

\section{Experiments}
\label{sec:exp}

\paragraph{Evaluation protocol.}
Quantitative experiments evaluate the Unitree G1 in simulation under the following protocol:
\begin{itemize}[leftmargin=*,itemsep=1pt,topsep=3pt]
\item \textbf{Released baselines.} Our controller runs in MJX~\cite{mujoco}; \metatron and \bfmzero use their released
policies, gains and inference settings in Newton. Same-simulator checks are in \cref{sec:supp:prompt}.
\item \textbf{Matched conditions.} Main baseline comparisons and ablations disable domain randomization and
observation noise for all controllers. Recovery, new tasks and transitions use our training randomization.
\item \textbf{Shared evaluation.} Methods receive the same test tasks and sampled start sets within each comparison.
Randomized reruns, reward-definition details and robustness checks are in \cref{sec:supp:prompt,sec:supp:reward}.
\end{itemize}

\subsection{Executing prompts: against a distilled controller}
\label{sec:exp:prompt}

\begin{figure}[t]
\centering
\includegraphics[width=\linewidth]{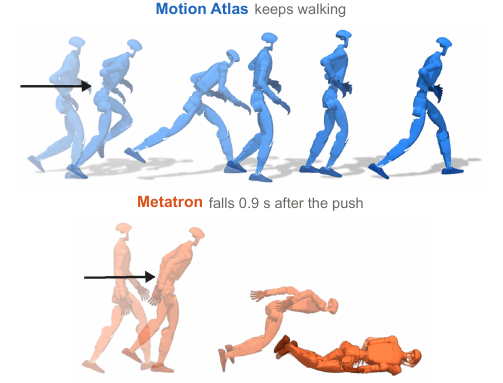}
\caption{\textbf{Pushed with 600\,N, \paper keeps walking and \metatron falls.} One episode of the steering test:
walking at 1\,m/s, pushed for 100\,ms along the direction of travel (arrow); poses from 0.2\,s before to 2.4\,s after the push.
Both outcomes are the most frequent at this force, where ours succeeds in 100\% of episodes and \metatron,
with its official preset, in 45\% (\cref{tab:metatron}).}
\label{fig:push}
\end{figure}

On full references the controller fails on 0.27\% of the 133{,}756 clips of its training library.
With partial prompts, our controller matches \metatron~\cite{metatron} at weak pushes and exceeds it at strong ones
across every quantitative test in the \metatron paper using its own prompts: walking to a waypoint under repeated pushes
and steering at 1\,m/s with one push (\cref{tab:metatron}), and reaching a point with one wrist.
Because that paper does not specify start states, waypoint distances or push times, we draw them once for both
controllers; \cref{tab:metatron} also lists its reported numbers.
\metatron runs with its official inference preset, in which a built-in recovery lets a fallen robot get up.

\begin{table}[t]
\centering
\small
\setlength{\tabcolsep}{3pt}
\begin{tabular}{@{}llcccccc@{}}
\toprule
 & & \multicolumn{6}{c}{Push force [N]} \\
\cmidrule(l){3-8}
Test & Method & 0 & 200 & 400 & 600 & 800 & 1000 \\
\midrule
Waypoint & \metatron$^\ast$ & 0.97 & 0.95 & 0.33 & 0.07 & 0.06 & -- \\
         & \metatron & 0.98 & 0.94 & 0.72 & 0.68 & 0.73 & -- \\
         & \paper & \best{0.99} & \best{0.99} & \best{0.98} & \best{0.98} & \best{0.98} & -- \\
\midrule
Steering & \metatron$^\ast$ & -- & \best{1.00} & \best{1.00} & 0.62 & 0.75 & 0.75 \\
         & \metatron & \best{1.00} & \best{1.00} & 0.80 & 0.45 & 0.70 & 0.90 \\
         & \paper & \best{1.00} & \best{1.00} & \best{1.00} & \best{1.00} & \best{1.00} & \best{0.99} \\
\midrule
No fall  & \metatron & \best{0.99} & 0.98 & 0.65 & 0.06 & 0.01 & 0.00 \\
         & \paper & \best{0.99} & \best{0.99} & \best{0.98} & \best{0.99} & \best{0.98} & \best{0.88} \\
\bottomrule
\end{tabular}
\caption{\textbf{\metatron's own push tests: level at low forces, \paper ahead from 400\,N.} Waypoint: walk to a waypoint under repeated pushes.
Steering: steer at 1\,m/s with one push; success is an upright torso 8\,s after it. No fall: steering episodes that
succeed with the robot never down (pelvis below 0.3\,m, or tilted beyond about 72 degrees, for 0.5\,s).
512 episodes per force. \metatron: as released. $\ast$: as reported in its paper~\cite{metatron}, on other episodes.}
\label{tab:metatron}
\end{table}

On wrist reaching, our controller hits the target in 100\% of 216 trials, against 93\% for \metatron (its paper
reports 83\%).
Waypoint success is 25--30 percentage points higher from 400\,N, and steering success is up to 55 points higher.
We match \metatron's training pushes~\cite{metatron}, using equivalent force pulses in place of velocity
perturbations. At 600\,N and above, \metatron falls in 94--100\% of steering episodes; its built-in
recovery can restore an upright pose by the 8\,s success check. The stricter no-fall metric separates these outcomes:
ours remains upright in 98\% of episodes at 800\,N and 88\% at 1000\,N, versus 1\% and 0\%
(\cref{tab:metatron,fig:push}). Three task seeds and a same-simulator check confirm the margins (\cref{sec:supp:prompt}).

\paragraph{Getting up.}
With the controller fixed, execution-aware segment search raises recovery from sitting, prone and supine from
24\%, 15\% and 7\% under kinematic selection to 68\%, 77\% and 91\%, respectively. No recovery episodes are used
in controller training. Constant standing prompts and \metatron's recovery module are compared in \cref{sec:supp:prompt}.

\subsection{Reward search outperforms BFM-Zero}
\label{sec:exp:reward}

\paper outperforms \bfmzero on its 16 paper-specified reward tasks, achieving 0.89 mean return versus 0.61--0.69
(\cref{tab:reward}). The suite covers standing, locomotion, spinning, ground postures and arm heights.
We use \bfmzero's released checkpoint and its ten inferred latents per task, reporting both their mean and the best
latent selected by simulated task reward. We add pushes, eight locomotion-and-hand combination tasks, and floor recovery.

Return is the mean per-step reward in $[0,1]$ over 10\,s, averaged over 192 episodes per task (64 starts in three
sets) and over tasks. Episodes continue after a fall; 95\% bootstrap intervals over starts are within $\pm0.005$.
Rewards use the suite's published form~\cite{fbcpr} and \bfmzero's paper-specified thresholds. Alternative scores under
its released reward code and the complete definitions are reported in \cref{sec:supp:reward}.

\begin{table*}[t]
\centering
\small
\setlength{\tabcolsep}{7pt}
\begin{tabular}{@{}llcccc@{}}
\toprule
Method & Variant & 16 rewards & Falls [\%] & Pushes & Combination \\
\midrule
\bfmzero & mean of the task's 10 latents      & 0.61 & 1.7 & 0.51 & -- \\
         & best of the task's 10 latents      & 0.69 & 0.1 & 0.58 & -- \\
\midrule
\paper & prompts                            & 0.89 & 0.2 & 0.80 & 0.70 \\
         & segments                           & 0.89 & 2.9 & 0.77 & 0.55 \\
         & prompts + segments                 & \best{0.90} & 3.5 & \best{0.81} & \best{0.72} \\
         & best variant per task              & 0.94 & 3.6 & 0.85 & 0.74 \\
\midrule
Ablations & prompts scored by their command (nominal)     & 0.84 & 0.1 & 0.75 & 0.17 \\
          & segments scored by their reference (kinematic) & 0.86 & 2.1 & 0.73 & 0.53 \\
          & prompts, one decision per episode             & 0.80 & 0.0 & 0.71 & 0.62 \\
\bottomrule
\end{tabular}
\caption{\textbf{\paper outperforms \bfmzero on its paper-specified reward tasks.} Mean return on the 16 tasks, share of episodes with a fall, return under pushes, and return on the eight combination tasks.
\paper: a search with the execution model every 0.5\,s; the ablations score without it or decide once.
\bfmzero: its released policy and latents, the best of ten picked per task by simulating these rewards (under
pushes for the push column); it releases none for the combination tasks (--).
Falls are counted on the 14 tasks
whose goal is not a pose on the ground. Bold: best without a per-task selection.}
\label{tab:reward}
\end{table*}

\begin{figure}[t]
\centering
\includegraphics[width=\linewidth]{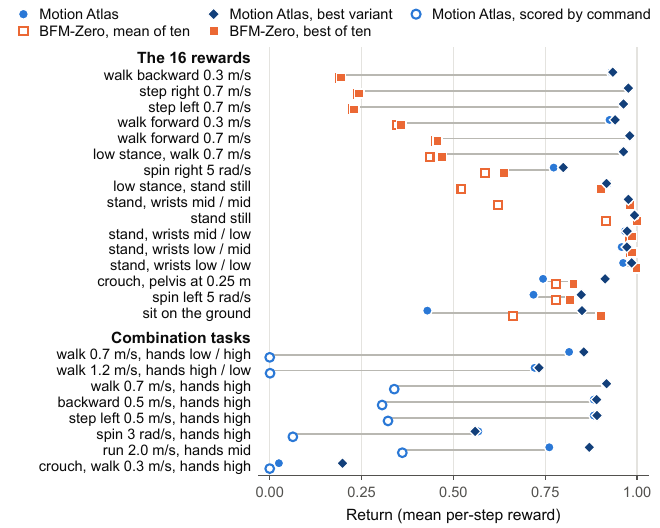}
\caption{\textbf{\paper outperforms \bfmzero's best task latents on every walking task; segment search enables ground-level sitting and crouching.} \paper: prompt search (filled circles) and the best
variant per task of \cref{tab:reward} (diamonds). \bfmzero: the mean of the task's ten latents (hollow squares) and the
best of the ten (filled). On the combination tasks, for which \bfmzero releases no latents, hollow circles are our prompts scored
by their command.}
\label{fig:pertask}
\end{figure}

\begin{figure*}[t]
\centering
\includegraphics[width=\linewidth]{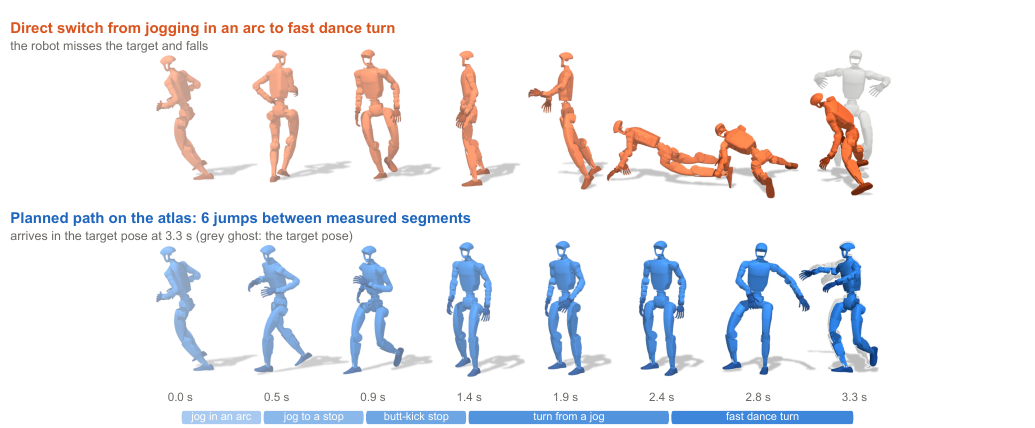}
\caption{\textbf{The plan reaches the target where a direct switch falls.} Same start (a jog in an arc) and target (a frame
of a fast dance turn; grey ghost). \emph{Top:} the reference is switched directly to the target clip. \emph{Bottom:} the planned
path, through library segments whose transitions were measured on the controller; bars: the clips it passes through
(some jumps stay within a clip). Robots at equal time steps, side by side. One query among those where the
direct switch fails and the plan succeeds, chosen by a rule fixed in advance (\cref{sec:supp:graph}).}
\label{fig:chain}
\end{figure*}

\begin{table}[t]
\centering
\small
\setlength{\tabcolsep}{3pt}
\begin{tabular}{@{}lccc@{}}
\toprule
Transition & Success & Hard half & Term. [\%] \\
\midrule
Direct switch                 & 0.740 & 0.539 & 13.7 \\
Direct switch, 1\,s early     & 0.871 & 0.765 & 6.2 \\
Keyframe prompt, 1\,s early   & 0.853 & 0.715 & 11.0 \\
\midrule
Graph, durations only   & 0.881 & 0.773 & 8.8 \\
Graph, calibrated cost  & \best{0.945} & \best{0.898} & \best{1.8} \\
Graph, per-edge cost    & 0.939 & 0.891 & 2.5 \\
\bottomrule
\end{tabular}
\caption{\textbf{Planning with the measured risk reaches the target most often,} on 512 queries between graph nodes.
A query succeeds if the episode does not terminate and the body error on the target clip is within 3\,cm of tracking
that clip without a jump. The jumps were measured without randomization; these runs have it. Hard half: the 256 queries with
source and target farthest apart in feature space. Term.: terminated by a fall.
Early: entering the target clip 1\,s before the target frame, possible for 435 queries, on which the other rows
change by at most 0.02; as a keyframe prompt, the controller sees only the target frame until then.
Graph costs: durations only, a success curve fitted on the measured transitions (calibrated), or
each edge's own outcome.}
\label{tab:graph}
\end{table}

\paragraph{Higher returns, including under pushes.}
Prompt search exceeds \bfmzero's best task latents by 0.20 in mean return (0.89 versus 0.69); under pushes, the gap
widens to 0.22 (0.80 versus 0.58; \cref{tab:reward}). It outperforms the best latent on every walking task
(\cref{fig:pertask}), with closer velocity tracking in the examples of \cref{fig:rewards}.
Prompt search is weaker on sitting and crouching, which require floor motions: switching to segment search with floor
motions raises sitting return to 0.85 and crouching to 0.91. Selecting between this segment search and a
joint search variant on a separate start set reaches 0.94; the joint variant's segment model also predicts task rewards.

\paragraph{The command--execution gap.} With the controller and prompt set fixed, execution prediction raises
return from 0.84 to 0.89 on the 16 rewards and from 0.17 to 0.70 on combination tasks. The benefit is largest where
the outcome differs from the command, in hand heights, crouch depth and spin rate. Selecting again every 0.5\,s
adds 0.09 over a single initial decision, with a similar gain under pushes.

\paragraph{Complementary candidate types.} Prompts match motion segments in return
(0.89 for both) with far fewer falls (0.2\% against 2.9\%), and searching both together gives 0.90. Floor-inclusive
segments support the recovery gains in \cref{sec:exp:prompt}, complementing the prompt interface.

\paragraph{New prompts and tasks.} With 544 prompts sampled anew at every
decision the return is unchanged (\cref{tab:ablation}). We wrote 13 further tasks after the prompt set was fixed,
adding no data or model: four velocity rewards with no matching prompt, two schedules that change the reward every
2.5\,s, and seven goals in the world frame. The search returns 0.89--0.92 on
velocity, schedules, points and headings, against 0.79--0.89 with nominal scoring (\cref{sec:supp:reward}).

\subsection{Composing motions: transitions on the atlas}
\label{sec:exp:graph}

Risk-calibrated planning reaches the target in 94.5\% of queries, against 74.0\% for a direct switch, 87.1\% for
a switch made one second early and 85.3\% for an early keyframe prompt (\cref{tab:graph}; one query in \cref{fig:chain}).
On the same graph, adding risk to duration-only planning raises success from 88.1\% to 94.5\%, reducing failures
by 54\%. Using each edge's measured outcome gives 93.9\%; the fitted success curve also assigns costs to
transitions that were never executed.

\begin{figure*}[t]
\centering
\includegraphics[width=\linewidth]{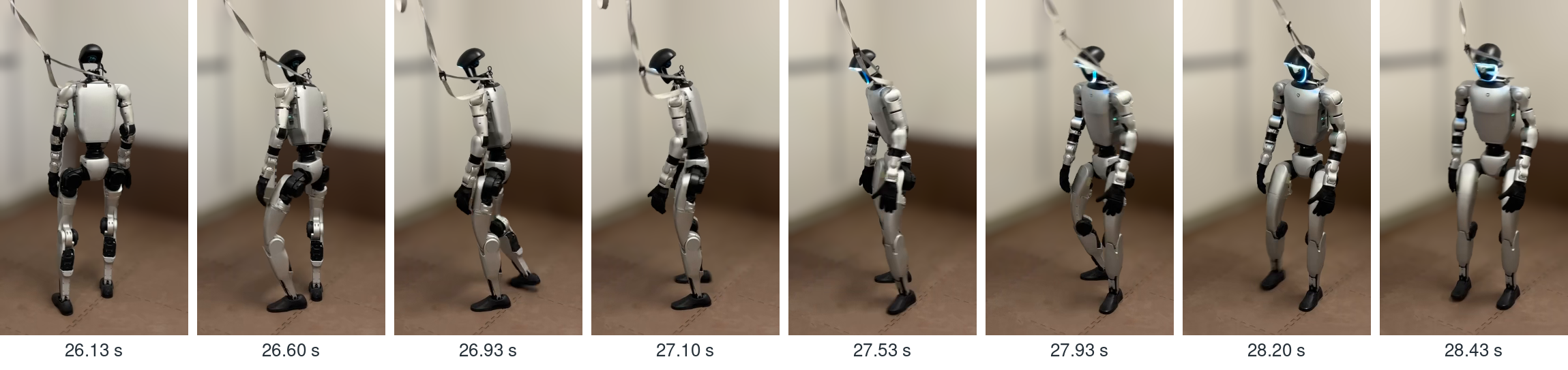}
\caption{\textbf{\paper executes joystick-selected motions on a real Unitree G1.}
Frames at the recorded timestamps show the hardware-adapted controller tracking library segments selected through
the atlas. The robot is connected to an overhead tether.}
\label{fig:real}
\end{figure*}

\subsection{Why the search works}
\label{sec:exp:ablation}

\begin{table}[t]
\centering
\small
\setlength{\tabcolsep}{4pt}
\begin{tabular}{@{}llcc@{}}
\toprule
Factor & Setting & 16 rewards & Comb. \\
\midrule
Prompts per decision & 544 & 0.90 & 0.69 \\
(sampled)            & 136 & 0.89 & 0.62 \\
                     & 34  & 0.86 & 0.47 \\
                     & 8   & 0.78 & 0.25 \\
\midrule
Model data           & all  & 0.89 & 0.70 \\
                     & 1/4  & 0.88 & 0.71 \\
                     & 1/16 & 0.87 & 0.69 \\
\midrule
Reward               & linear fit   & 0.61 & 0.44 \\
\midrule
Segment library      & full  & 0.89 & 0.55 \\
(segment search)     & 1/10  & 0.87 & 0.41 \\
                     & 1/100 & 0.82 & 0.29 \\
\bottomrule
\end{tabular}
\caption{\textbf{Nonlinear reward evaluation and library scale drive performance, while the execution model remains robust with $16\times$ less training data.} Returns as in \cref{tab:reward}.
Prompts: sampled at every decision, from ranges that contain the hand-made set. Reward: the task's reward replaced by its best linear fit. Segment library: share searched.}
\label{tab:ablation}
\end{table}

\paragraph{Direct nonlinear reward evaluation.}
Replacing each nonlinear reward with its best linear fit in the predicted outcome quantities reduces return from
0.89 to 0.61 on the 16 tasks (31\%) and from 0.70 to 0.44 on combination tasks (37\%), hitting speed and height bands
hardest. Unlike successor-feature methods, which learn linear reward features, scoring predicted body outcomes handles
arbitrary nonlinear rewards directly.

\paragraph{Data-efficient execution prediction.}
Reducing model training data by $16\times$ drops return by only 0.02 on the 16 tasks (0.89 to 0.87) and 0.01 on
combination tasks (0.70 to 0.69).

\paragraph{Library scale and candidate coverage.}
A $100\times$ smaller segment library reduces combination return from 0.55 to 0.29 (47\%), supporting the value of
broad motion coverage. Randomly sampling 544 prompts matches the fixed set, while reducing candidates to eight
lowers combination return from 0.69 to 0.25. Coverage matters more for simultaneous locomotion and hand goals than
for the 16-task suite, which still reaches 0.78 with eight prompts.

\paragraph{Look-ahead horizon.}
A one-second look-ahead is best: half a second is too short for the hand tasks, and longer windows lose where the
reward changes within them (\cref{sec:supp:reward}).

\subsection{Real-robot deployment and scene extension}
\label{sec:real}

\paragraph{Real-world deployment.}
We deploy a hardware-adapted controller on a Unitree G1 with onboard computation. A joystick selects human motion
segments through the atlas, which the controller tracks (\cref{fig:real}). Fine-tuned for actuator limits and latency
(\cref{sec:supp:real}), the deployed variant qualitatively validates the prompt-and-track interface on hardware.

\paragraph{Scene extension in simulation.}
Although trained without objects, the controller completes stand--sit--stand motions with a seat placed at the
reference location. Lowering the seated phase by 10\,cm yields 44--60\% success across three seat configurations,
versus 35--40\% for \metatron with its scene input. Our controller receives a full reference, while \metatron receives
torso goals, so these are illustrative results under different inputs. \Cref{sec:supp:scene} gives the seat-load criterion,
trial counts and full comparison. This extension motivates adding scene observations to the controller and execution
model.

\section{Limitations}
\label{sec:limitations}

The atlas limits the available behaviors, and a one-second horizon relies on recorded segments for longer actions
such as sitting and floor recovery. Longer horizons would need models that stay accurate over long
rollouts~\cite{cloningworlds}. Predicting mean outcomes can bias nonlinear reward estimates. The controller
has no scene perception and is trained on flat ground; extending the search to terrain and object interaction will
require scene-conditioned predictions.

\section{Conclusion}
\label{sec:conclusion}

\paper combines an end-to-end promptable controller with an atlas of measured transitions and predicted execution
outcomes. Test-time search adapts the frozen controller to rewards, goals and target motions. The system outperforms
\bfmzero on the 16 paper-specified reward tasks and \metatron on strong-push and wrist-reaching tests, while
risk-calibrated planning improves transition reliability.
Separating reusable motion control from explicit task selection provides a practical foundation for zero-shot
humanoid adaptation.

\section*{Acknowledgments}
We thank the Open Path AI Foundation and Zillion Network (\url{https://zillion.network/}) for providing computational
resources and infrastructure support for this work.

\section*{LLM Usage Statement}
We used large language models (Claude, Anthropic, and Codex, OpenAI) as assistants. Claude helped draft and edit the
text of the paper, write and debug code for experiments, analysis and figures, and organize experiment runs and
records. Codex assisted with manuscript editing and layout checks. The authors designed the method and the experiments, checked every reported number against the experiment
records, and reviewed and take responsibility for all content. The models were not used to generate experimental data
or results.

{
    \small
    \bibliographystyle{ieeenat_fullname}
    \bibliography{main}
}

\clearpage
\appendix
\crefalias{section}{appendix}
\renewcommand{\thesection}{\Alph{section}}
\renewcommand{\thefigure}{S\arabic{figure}}
\renewcommand{\thetable}{S\arabic{table}}
\renewcommand{\theequation}{S\arabic{equation}}
\renewcommand{\theHfigure}{S\arabic{figure}}
\renewcommand{\theHtable}{S\arabic{table}}
\renewcommand{\theHequation}{S\arabic{equation}}
\setcounter{figure}{0}
\setcounter{table}{0}
\setcounter{equation}{0}
\twocolumn[
    \centering
    \Large
    \textbf{\thetitle}\\
    \vspace{0.5em}Appendix \\
    \vspace{1.0em}
]

\section{Method details}
\label{sec:supp:method}

\paragraph{Prompts.}
The controller reads one prompt input with four parts, any of which may be absent.
The \emph{reference channel} holds the next ten frames of a full-body reference.
The \emph{global stream} holds five future keyframes of the torso, the two wrists and the two ankles in the world
frame; each carries its time to arrival and per-body masks, so that a keyframe may give a position, a rotation or both,
and for the torso its horizontal position, height, full rotation or heading separately.
The \emph{local stream} holds the same five keyframes with each target pose expressed in its own heading frame, which
specifies a body shape without placing it in the world.
The \emph{velocity command} is a planar velocity and a yaw rate in the robot's heading frame.
Keyframes lie 0.1--2\,s apart.
This covers the prompt types of recent promptable controllers~\cite{maskedmimic,metatron}: full references, sparse
keyframes and partial goals.

\paragraph{Atlas entries.}
\emph{Motion segments} are one-second pieces of 133{,}756 retargeted clips (271 hours) of BONES-SEED~\cite{bonesseed},
issued as full references.
\emph{Parametric prompts} use the partial-goal interface directly. A parametric prompt has 13 parameters: a planar
velocity, a yaw rate, a change of torso height, and for each wrist a target position, given in the local or the
global stream or left free.
The fixed set of 544 combines 32 lower-body commands (standing; forward at 0.3--2.5\,m/s; sideways and backward at
0.3--0.8\,m/s; spins at 3--6\,rad/s; three crouch depths at 0, 0.3 and 0.7\,m/s) with 17 hand commands (free, or four
pairs of low, middle and high wrist heights, each in the local stream, in the global stream and in the global stream
raised by 0.14 and 0.28\,m, since the controller under-reaches high targets).
The \emph{sampled} prompts of \cref{tab:ablation} are drawn anew at every decision: a lower-body command (standing 12\%,
forward 34\% at 0.1--2.6\,m/s, sideways 16\% and backward 10\% at 0.2--0.95\,m/s, any direction 10\% at 0.1--1.0\,m/s,
spinning 18\% at 1.5--6.5\,rad/s), a torso lowered by 0.08--0.33\,m with probability 0.35 when standing or slower than
0.8\,m/s, and free hands with probability 0.3, otherwise one target per wrist at one of three height ranges
(0.65--0.80, 1.05--1.40 or 1.35--1.75\,m), 70\% in the global stream.

\paragraph{Execution model.}
The model $f_\theta(s_t, c)$ predicts ten 0.1\,s bins, each with 31 body-level quantities: pelvis velocity, yaw rate, height
and tilt, the heading change and displacement since the prompt was issued, wrist and ankle positions relative to the
pelvis, shoulder heights, wrist speeds, joint power, foot contacts and a flag for being down.
The state is 142 numbers: 71 heading-invariant proprioceptive features, the previous action and the 14 tracked bodies
relative to the pelvis in the heading frame.
A motion segment is encoded by its reference over the next second in ten bins of 26 quantities, the reference pose at
its first frame (42 numbers) and the difference of that pose from the robot's (42); a parametric prompt by its 13
parameters.
Each of the two models is a four-layer perceptron trained by regression: the segment model on 978{,}107 one-second
windows of the controller executing library segments from states off the reference, the prompt model on 586{,}631
windows under random prompts. Neither sees a reward.

\paragraph{Search.}
Every 0.5\,s the search scores its candidates and issues
\begin{equation}
    c^\star = \arg\max_{c}\; \textstyle\sum_{k=1}^{10} w_k\, r\big(f_\theta(s_t, c)_k\big),
    \label{eq:search_full}
\end{equation}
where $w_k \propto 0.98^{5(k-1)}$ and $r$ is the task reward applied to each predicted bin (discounting by 0.98 per 50\,Hz step over five steps per bin,
giving $\gamma = 0.98^5 \approx 0.90$ in \cref{eq:search}).
The candidates are the 544 parametric prompts, or 128 motion segments: the continuation of the current segment, the
63 segments nearest in pose among the 20{,}000 whose own reference scores best on the reward, the 32 nearest in pose
in the whole library, and 32 drawn at random from those 20{,}000.
For 1{,}600 simulated episodes at once (870{,}400 candidates) a decision takes about 0.1\,s on one GPU.
At a switch the new reference is moved onto the robot's torso in position and heading, and the prompt is cross-faded
over 0.2\,s.
\emph{Kinematic search}, the segment ablation, replaces $f_\theta(s_t,c)$ by the reference of $c$ and adds a pose-mismatch
penalty $0.1\,d_{\mathrm{pose}}$; \emph{nominal scoring}, the prompt ablation, takes the command itself as the
outcome and, among tied prompts, the first in a fixed order.

\paragraph{Measured transitions and planning.}
On 1{,}972 clips we build a graph whose nodes are frames. Each node is linked to its eight nearest frames in a feature
space of joint angles, wrist and ankle positions relative to the pelvis, pelvis height, tilt and velocity, foot contact
and the pelvis path over the next second, plus its four nearest frames from another motion category; links are made
symmetric, giving 2.41 million candidate jumps.
Every jump is executed with the controller in simulation: one second on the source clip, the switch, and 1.5\,s on the
target clip. A jump succeeds if the episode does not terminate and the body error over the last half second is within
3\,cm of the error of the same frames tracked without a jump.
A plan is a shortest path in which following a clip costs $\beta$ per second and a jump costs $-\log p + \beta$ times
its duration, with $\beta = 0.05$ and $p$ either the jump's measured success or a logistic curve of feature distance
fitted on all measured jumps.

\paragraph{Joystick.}
On the real robot a joystick command is answered by motion matching every 0.1\,s: among locomotion and standing clips
we pick the frame whose future pelvis path best matches the commanded one, with the same re-anchoring and cross-fade,
and the controller tracks the matched motion.

\section{Controller training}
\label{sec:supp:controller}

One network is trained with one algorithm in two phases, each about four hours on one NVIDIA B200 GPU.
The algorithm follows $\nabla$Mimic~\cite{nablamimic} and $\nabla$PO~\cite{nablapo}, which improve the policy on short rollouts with a
terminal value through analytic gradients of a differentiable simulator~\cite{nablaengine} (see also~\cite{supermimic}); the tracking
reward uses the terms of BeyondMimic~\cite{beyondmimic} over 14 bodies.
The first phase trains a tracker on full references for 37{,}500 updates. The second continues from it for 22{,}000
updates and adds masked episodes, whose share rises linearly to 60\%.
In a masked episode the reference channel is hidden and the global stream, the local stream and the velocity command
are each shown with probability 0.5, all derived from the hidden reference; the reward mixes tracking of the hidden
reference, weighted from 0.6 down to 0.05 as the prompt gets sparser, with arrival at the shown keyframes and the
velocity term (\cref{eq:mask}). Masked episodes also receive horizontal torso pushes of up to 1000\,N for 100\,ms every
1--3\,s. \Cref{tab:hyper} lists the settings.

\begin{table}[t]
\centering
\footnotesize
\setlength{\tabcolsep}{4pt}
\begin{tabular}{@{}l>{\raggedright\arraybackslash}p{0.56\linewidth}@{}}
\toprule
Setting & Value \\
\midrule
Environments, rollout & 4{,}096; 64 steps at 50\,Hz \\
Discount, GAE $\lambda$ & 0.99, 0.95 \\
Learning rate & $2\times10^{-5}$, decayed to $0.1\times$ \\
Updates & 37{,}500 (phase 1), 22{,}000 (phase 2) \\
Actor input & 10-frame history of 93-dim proprioception, prompt \\
Actor & MLP (2048, 1024, 512, 256), ELU; 32-dim tanh prompt latent \\
Critic & MLP (256, 128), privileged state \\
Evaluated policy & EMA of the actor, decay 0.9995 \\
Episode length & 500 steps (10\,s) \\
Randomization & foot friction $\mathcal{U}[0.3, 1.2]$, encoder bias $\pm0.01$\,rad, torso center of mass, observation noise \\
\bottomrule
\end{tabular}
\caption{\textbf{Training settings} of the controller.}
\label{tab:hyper}
\end{table}

Both additions of the second phase are necessary (\cref{tab:ctrl_ablation}). Without masked episodes the controller cannot follow goal prompts at all, and without pushes in training it does not
survive strong pushes.
At full length, the last change of the recipe mainly buys tracking of full references, removing about 70\% of the
failed clips (0.88\% to 0.27\% of the library), and steering under the strongest push (0.93 to 0.99).

\begin{table}[t]
\centering
\footnotesize
\setlength{\tabcolsep}{1.6pt}
\begin{tabular}{@{}lccccccc@{}}
\toprule
 & \multicolumn{2}{c}{Waypoint} & \multicolumn{2}{c}{Steering} & Reach & \multicolumn{2}{c}{Track fails} \\
\cmidrule(lr){2-3}\cmidrule(lr){4-5}\cmidrule(l){7-8}
Variant & 0\,N & 800\,N & 600\,N & 1000\,N & & test & all\,\% \\
\midrule
\multicolumn{8}{@{}l}{\emph{Full training (22k updates)}} \\
Base              & 0.99 & 0.99 & 0.98 & 0.91 & 1.00 & 97 & 1.01 \\
+ step sizes      & 1.00 & 0.99 & 0.98 & 0.93 & 1.00 & 84 & 0.88 \\
+ ref.\ ep.\ (final) & 0.99 & 0.98 & 1.00 & 0.99 & 1.00 & 18 & 0.27 \\
\midrule
Phase-1 tracker & -- & -- & -- & -- & -- & 3 & 0.17 \\
\midrule
\multicolumn{8}{@{}l}{\emph{Early in training (2k updates)}} \\
Baseline            & 0.75 & 0.13 & 0.72 & 0.01 & 0.03 & -- & -- \\
No masked ep. & 0.03 & 0.00 & 0.00 & 0.05 & 0.00 & -- & -- \\
\midrule
\multicolumn{8}{@{}l}{\emph{Early in training (3k updates)}} \\
Baseline            & 0.73 & 0.45 & 0.95 & 0.54 & 0.52 & -- & -- \\
No pushes           & 0.94 & 0.28 & 0.29 & 0.14 & 0.48 & -- & -- \\
\bottomrule
\end{tabular}
\caption{\textbf{Controller ablations} on the tests of \cref{tab:metatron}. Track fails: failed clips when following
full references without pushes, on a 1{,}024-clip test set and as a share of all 133{,}756 clips.
\emph{Base}: pushes in all episodes, a hold of the last frame after clips that end at rest, and a different
termination rule in full-reference episodes. \emph{+ step sizes}: smaller update steps. \emph{+ ref.\ ep.}: full-reference
episodes trained as in phase 1, pushes in masked episodes only; this is the final controller.
The phase-1 tracker has no prompt interface. The early rows show what matters early in training, each next to its
own baseline.}
\label{tab:ctrl_ablation}
\end{table}

\section{Metatron's tests in full}
\label{sec:supp:prompt}

\begin{figure}[t]
\centering
\includegraphics[width=\linewidth]{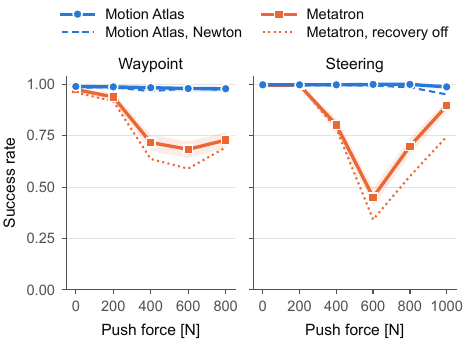}
\caption{\textbf{Success under pushes.} Solid: \paper in MJX and \metatron with its official preset, with 95\%
intervals (512 episodes per force). Dashed: \paper in \metatron's Newton environment. Dotted: \metatron with its
built-in recovery off.}
\label{fig:pushcurves}
\end{figure}

\paper is ahead of \metatron from 400\,N on, in every variant we ran.
\Cref{tab:metatron_full,fig:pushcurves} expand \cref{tab:metatron} with three additional conditions: \metatron with its built-in recovery
switched off, our controller inside \metatron's own Newton environment, and the variant of our controller deployed on
the real robot.
Recovery helps \metatron only where it has already fallen: from 600\,N on it goes down in 94--100\% of the steering
episodes and is counted as successful when it is upright again after 8\,s. Counting only episodes without a fall, it
succeeds in 6\% at 600\,N and in at most 1\% above, with recovery on or off; ours succeeds in 99\%, 98\% and 88\% at
600, 800 and 1000\,N.

The margins hold in \metatron's simulator. Run in its Newton environment on the same episodes, our controller scores
0.98 / 0.99 / 0.97 / 0.98 / 0.97 on the waypoint test (0--800\,N), 1.00 / 1.00 / 1.00 / 0.99 / 0.99 / 0.95 on steering
(0--1000\,N) and 99.5\% on reaching, at most 4 points below its MJX numbers and still 24--30 points above \metatron on
the waypoint test from 400\,N and 19, 54, 29 and 5.5 points above it on steering at 400--1000\,N.
They also hold across task seeds. The waypoint test draws waypoints and pushes at random, so we repeat it with three
seeds: mean success at 0--800\,N is 0.987 / 0.994 / 0.992 / 0.989 / 0.977 for ours and 0.973 / 0.936 / 0.732 / 0.688 /
0.723 for \metatron, ours ahead in every seed from 200\,N. The steering and reaching tests have no random draws.
On reaching, ours reaches 100\% of 216 targets (final error 5.2\,cm), \metatron 93\% (6.9\,cm), the deployed variant 99.5\%.

\begin{table}[t]
\centering
\footnotesize
\setlength{\tabcolsep}{2.6pt}
\begin{tabular}{@{}llcccccc@{}}
\toprule
 & & \multicolumn{6}{c}{Push force [N]} \\
\cmidrule(l){3-8}
Test & Method & 0 & 200 & 400 & 600 & 800 & 1000 \\
\midrule
Waypoint & \metatron$^\ast$ & 0.97 & 0.95 & 0.33 & 0.07 & 0.06 & -- \\
         & \metatron, rec.\ off & 0.96 & 0.92 & 0.64 & 0.59 & 0.69 & -- \\
         & \metatron & 0.98 & 0.94 & 0.72 & 0.68 & 0.73 & -- \\
         & \paper    & 0.99 & 0.99 & 0.98 & 0.98 & 0.98 & -- \\
         & \paper, deployed & \best{1.00} & \best{1.00} & \best{1.00} & \best{1.00} & \best{1.00} & -- \\
\midrule
Steering & \metatron$^\ast$ & -- & \best{1.00} & \best{1.00} & 0.62 & 0.75 & 0.75 \\
         & \metatron, rec.\ off & \best{1.00} & \best{1.00} & 0.79 & 0.34 & 0.55 & 0.75 \\
         & \metatron & \best{1.00} & \best{1.00} & 0.80 & 0.45 & 0.70 & 0.90 \\
         & \paper    & \best{1.00} & \best{1.00} & \best{1.00} & \best{1.00} & \best{1.00} & \best{0.99} \\
         & \paper, deployed & \best{1.00} & \best{1.00} & \best{1.00} & \best{1.00} & 0.99 & 0.98 \\
\midrule
No fall  & \metatron & 0.99 & 0.98 & 0.65 & 0.06 & 0.01 & 0.00 \\
         & \paper    & 0.99 & 0.99 & 0.98 & 0.99 & 0.98 & 0.88 \\
\bottomrule
\end{tabular}
\caption{\textbf{\metatron's push tests, all variants.} 512 episodes per force. $\ast$: as reported in its
paper~\cite{metatron}, on other episodes. \metatron runs its released policy in Newton with its official preset;
rec.\ off: its built-in recovery switched off. \paper runs in MJX without randomization; deployed: the variant run on
the real robot (\cref{sec:supp:real}). No fall: steering episodes that succeed with the robot never down.}
\label{tab:metatron_full}
\end{table}

Domain randomization costs little success and some falls (\cref{tab:metatron_dr}). With the friction, encoder-bias,
mass and observation-noise randomization of training, on the same episodes and with two random draws, success changes
by at most 2.5 points, only at the strongest pushes; the share of steering episodes that succeed without a fall drops
from 98\% to 92\% at 800\,N and from 88\% to 77\% at 1000\,N, still far above \metatron's 1\% and 0\%.

\begin{table}[t]
\centering
\footnotesize
\setlength{\tabcolsep}{2.6pt}
\begin{tabular}{@{}llcccccc@{}}
\toprule
 & & \multicolumn{6}{c}{Push force [N]} \\
\cmidrule(l){3-8}
Test & Setting & 0 & 200 & 400 & 600 & 800 & 1000 \\
\midrule
Waypoint & no rand. & 0.986 & 0.990 & 0.988 & 0.996 & 0.984 & -- \\
         & rand., draw 1 & 0.986 & 0.988 & 0.986 & 0.982 & 0.961 & -- \\
         & rand., draw 2 & 0.984 & 0.984 & 0.986 & 0.988 & 0.959 & -- \\
\midrule
Steering & no rand. & 0.998 & 0.998 & 0.996 & 1.000 & 1.000 & 0.992 \\
         & rand., draw 1 & 0.998 & 0.996 & 0.998 & 0.996 & 0.990 & 0.967 \\
         & rand., draw 2 & 0.998 & 0.998 & 0.998 & 0.994 & 0.986 & 0.979 \\
\midrule
No fall  & no rand. & 0.990 & 0.990 & 0.980 & 0.988 & 0.977 & 0.877 \\
         & rand., draw 1 & 0.990 & 0.988 & 0.984 & 0.971 & 0.916 & 0.779 \\
         & rand., draw 2 & 0.992 & 0.988 & 0.988 & 0.979 & 0.928 & 0.770 \\
\bottomrule
\end{tabular}
\caption{\textbf{\paper on \metatron's tests with and without domain randomization,} same 512 episodes per force.
``No rand.'' is a rerun of \cref{tab:metatron} that kept per-episode records; it differs from it by at most 1.6 points.}
\label{tab:metatron_dr}
\end{table}

\paragraph{Getting up.}
The controller never saw a recovery episode, yet one constant standing prompt brings it up from supine in 94\% of the
episodes (\cref{tab:getup}). From sitting and prone the prompt alone is not enough, and segment search with the
execution model does the work: 68\% and 77\%, against 24\% and 15\% when segments are chosen by their reference.
\metatron's built-in recovery, trained with recovery data, is ahead from sitting and prone and level from supine;
given a plain standing prompt it falls behind ours from sitting and supine.

\begin{table}[t]
\centering
\small
\setlength{\tabcolsep}{3.5pt}
\begin{tabular}{@{}lccc@{}}
\toprule
Controller and prompt & Sit & Prone & Supine \\
\midrule
\metatron, built-in recovery   & \best{0.85} & \best{0.88} & 0.92 \\
\metatron, standing prompt     & 0.44 & 0.58 & 0.22 \\
\midrule
\paper, standing prompt          & 0.54 & 0.13 & \best{0.94} \\
\paper, segments, kinematic      & 0.24 & 0.15 & 0.07 \\
\paper, segments, execution model & 0.68 & 0.77 & 0.91 \\
\bottomrule
\end{tabular}
\caption{\textbf{Getting up from the floor:} share of episodes in which the robot stands for 1\,s within 10\,s, from
546 floor starts (192 sitting, 192 prone, 162 supine) in three start sets. Standing prompt: a constant zero-velocity,
standing-height prompt (recovery off for \metatron); ours also places the wrists at the sides. Segment rows: a search
every 0.5\,s over a library that keeps floor segments. Every successful episode of ours is still standing at the end.
\metatron runs in Newton, ours in MJX with domain randomization.}
\label{tab:getup}
\end{table}

\section{Reward tasks in full}
\label{sec:supp:reward}

\paragraph{Definitions.}
We write the 16 rewards in the form of the suite~\cite{fbcpr} with the thresholds \bfmzero's paper states. Let
$\mathrm{tol}(x; a, b, m)$ be 1 on $[a, b]$ and decay to 0.1 at distance $m$ outside it (Gaussian), or linearly to 0
for $\mathrm{tol}_\ell$ (to 0.01 for the height terms). With pelvis height $z$, the vertical component $u$ of the
torso's up axis ($u_p$ for the pelvis), planar pelvis velocity $v$ in the heading frame, yaw rate $\omega$ and world
wrist heights $h_{L}, h_{R}$:
\begin{align*}
\mathrm{stand} &= \mathrm{tol}_\ell(z; 0.6, \infty, 0.6)\,\mathrm{tol}_\ell(u; 0.9, \infty, 1.9),\\
\mathrm{still} &= \tfrac12\big[\mathrm{tol}(v_x; 0, 0, 0.5) + \mathrm{tol}(v_y; 0, 0, 0.5)\big],\\
r_{\mathrm{loco}}(\theta, s) &= \mathrm{stand}\cdot\mathrm{move}\cdot\tfrac12\big(1 + \cos\angle(v, \theta)\big),\\
\mathrm{move} &= \tfrac16\big(5\,\mathrm{tol}(|v|; 0.9s, 1.1s, s/2) + 1\big),\\
r_{\mathrm{rot}}(w) &= \mathrm{tol}_\ell(\omega; w, w{+}5, w/2)\\
 &\quad\cdot\mathrm{tol}_\ell(z; 0.5, \infty, 0.5)\,\mathrm{tol}_\ell(u_p; 0.9, \infty, 0.9),\\
r_{\mathrm{arms}} &= \mathrm{stand}\cdot\mathrm{still}\cdot a_L a_R,\quad a = \tfrac15\big(4\,\mathrm{tol}_\ell(h) + 1\big),\\
r_{\mathrm{ground}}(g) &= \mathrm{tol}_\ell(z; g, g{+}0.1, 0.7)\,\mathrm{tol}_\ell(u; 0.9, \infty, 1.9)\cdot\mathrm{still}.
\end{align*}
The Gaussian in move falls to 0.5 at its margin; for standing ($s = 0$) the move and direction terms are
replaced by $\mathrm{still}$, and the low stance and the low walk replace the height term by
$\mathrm{tol}_\ell(z; L, L{+}0.15, 0.1)$ with $L = 0.5$ and $0.6$\,m. Wrist heights are \emph{low}, 0.6--0.8\,m (margin
0.2), or \emph{mid}, at least 1.0\,m (margin 0.1). The 16 tasks are standing still, the low stance, walking at
0.7\,m/s forward, left and right, at 0.3\,m/s forward and backward, the low walk at 0.7\,m/s, spinning at $\pm5$\,rad/s,
sitting on the ground ($g = 0$), crouching ($g = 0.25$\,m) and the four arm pairs. Sitting and crouching have no formula
in \bfmzero's paper; $r_{\mathrm{ground}}$ is our reading.
A combination task multiplies a locomotion reward by $\mathrm{tol}_\ell(h_L)\,\mathrm{tol}_\ell(h_R)$, with a
\emph{high} level of at least 1.3\,m (margin 0.15) added to low and mid (\cref{tab:combo_pertask}).
The return of an episode is the mean per-step reward over 500 steps (10\,s), without discount and without termination.

\begin{table*}[t]
\centering
\small
\setlength{\tabcolsep}{5pt}
\begin{tabular}{@{}lccc@{\hspace{24pt}}ccc@{}}
\toprule
 & \multicolumn{3}{c}{No pushes} & \multicolumn{3}{c}{Pushes} \\
\cmidrule(r{12pt}){2-4}\cmidrule(l){5-7}
 & & \multicolumn{2}{c}{\bfmzero} & & \multicolumn{2}{c}{\bfmzero} \\
\cmidrule(lr){3-4}\cmidrule(l){6-7}
Task & \paper & mean of 10 & best of 10 & \paper & mean of 10 & best of 10 \\
\midrule
stand still                & 0.99 & 0.92 & \best{1.00} & \best{0.91} & 0.71 & 0.81 \\
low stance                 & \best{0.92} & 0.52 & 0.90 & \best{0.82} & 0.43 & 0.65 \\
walk forward 0.7\,m/s      & \best{0.98} & 0.45 & 0.46 & \best{0.91} & 0.42 & 0.42 \\
walk left 0.7\,m/s         & \best{0.96} & 0.23 & 0.23 & \best{0.89} & 0.23 & 0.23 \\
walk right 0.7\,m/s        & \best{0.98} & 0.24 & 0.24 & \best{0.91} & 0.24 & 0.24 \\
walk forward 0.3\,m/s      & \best{0.93} & 0.35 & 0.36 & \best{0.82} & 0.31 & 0.31 \\
walk backward 0.3\,m/s     & \best{0.93} & 0.19 & 0.19 & \best{0.81} & 0.18 & 0.18 \\
low walk 0.7\,m/s          & \best{0.96} & 0.43 & 0.47 & \best{0.89} & 0.39 & 0.41 \\
spin left 5\,rad/s         & 0.72 & 0.78 & \best{0.82} & 0.67 & 0.72 & \best{0.74} \\
spin right 5\,rad/s        & \best{0.77} & 0.59 & 0.64 & \best{0.71} & 0.56 & 0.61 \\
sit on the ground          & 0.43 & 0.66 & \best{0.90} & 0.38 & 0.65 & \best{0.87} \\
crouch                     & 0.74 & 0.78 & \best{0.83} & 0.67 & 0.69 & \best{0.74} \\
arms low / low             & 0.96 & \best{1.00} & \best{1.00} & \best{0.86} & 0.76 & 0.80 \\
arms low / mid             & 0.96 & 0.98 & \best{0.99} & \best{0.86} & 0.77 & 0.77 \\
arms mid / low             & 0.97 & 0.98 & \best{0.99} & \best{0.87} & 0.69 & 0.70 \\
arms mid / mid             & 0.97 & 0.62 & \best{0.98} & \best{0.88} & 0.36 & 0.73 \\
\midrule
Mean                       & \best{0.89} & 0.61 & 0.69 & \best{0.80} & 0.51 & 0.58 \\
\bottomrule
\end{tabular}
\caption{\textbf{The 16 reward tasks, per task.} \paper: prompt search with the execution model, the main row of
\cref{tab:reward}. \bfmzero: the mean over the task's ten released latents and the best of the ten, picked per task by
simulating the reward (under pushes for the push columns). Mean per-step reward over 192 episodes per task, no
randomization.}
\label{tab:pertask}
\end{table*}

\paragraph{Per task.}
\paper wins every walking task, by 0.49--0.74 over \bfmzero's best latent, and the low stance and one of the spins
(\cref{tab:pertask}). The best latent wins sitting and crouching, which need floor motions that prompt search does not
issue (segment search reaches 0.85 and 0.91 there), the other spin, and the three arm pairs with a low wrist, by
0.02--0.04. Under pushes \paper wins 13 of the 16.
On the combination tasks the execution model is what makes the prompts usable (\cref{tab:combo_pertask}): scored by
their command, the prompts that name the right wrist heights fall short of them and the return collapses to 0.17.
Crouching with both hands high stays out of reach for every prompt.

\begin{table}[t]
\centering
\footnotesize
\setlength{\tabcolsep}{3pt}
\begin{tabular}{@{}lccc@{}}
\toprule
Combination task & Nominal & One dec. & \paper \\
\midrule
walk 0.7\,m/s, hands high      & 0.34 & 0.75 & \best{0.92} \\
walk 1.2\,m/s, high / low      & 0.00 & 0.37 & \best{0.72} \\
walk 0.7\,m/s, low / high      & 0.00 & 0.63 & \best{0.82} \\
sideways 0.5\,m/s, hands high  & 0.32 & 0.85 & \best{0.88} \\
backward 0.5\,m/s, hands high  & 0.31 & 0.83 & \best{0.88} \\
run 2.0\,m/s, hands mid        & 0.36 & \best{0.83} & 0.76 \\
crouch walk 0.3\,m/s, hands high & 0.00 & 0.00 & \best{0.03} \\
spin 3\,rad/s, hands high      & 0.06 & \best{0.67} & 0.57 \\
\midrule
Mean                           & 0.17 & 0.62 & \best{0.70} \\
\bottomrule
\end{tabular}
\caption{\textbf{Combination tasks, per task.} Locomotion reward times hand-height terms; high: at least 1.3\,m.
Nominal: prompts scored by their command; one dec.: the execution model decides once at the start; \paper: it decides
every 0.5\,s. No randomization, 192 episodes per task.}
\label{tab:combo_pertask}
\end{table}

\paragraph{Released reward code.}
\bfmzero's released reward code differs from its paper on the tasks that ask the robot to hold still: it multiplies
standing, the low stance and the arm raises by a factor against torso rotation above 0.1\,rad/s, uses a 0.2\,m/s
margin for not moving, and puts the stance thresholds at 0.5\,m and 0.475--0.525\,m.
\Cref{tab:pubcode} repeats the comparison with the search and the score both on that code.
Prompt search is level with \bfmzero's best latent (0.68) and ahead of the mean of its latents (0.56), and
kinematic segment search, which tracks recorded standing clips, is ahead of both (0.75).
Our \bfmzero setup reproduces its own scale: the mean over its released latents is 304 per 500 steps on these tasks,
against 299.3 in its paper for its privileged model without randomization on its 24 tasks.

\begin{table}[t]
\centering
\footnotesize
\setlength{\tabcolsep}{3pt}
\begin{tabular}{@{}lccc@{}}
\toprule
 & Paper's & \multicolumn{2}{c}{Released code} \\
\cmidrule(l){3-4}
Method & description & no pushes & pushes \\
\midrule
\bfmzero, mean of 10            & 0.61 & 0.56 & 0.37 \\
\bfmzero, best of 10            & 0.69 & 0.68 & -- \\
\midrule
\paper, prompts                 & 0.89 & 0.68 & 0.50 \\
\paper, segments                & 0.89 & 0.70 & 0.52 \\
\paper, prompts + segments      & \best{0.90} & 0.68 & -- \\
\paper, segments, kinematic     & 0.86 & \best{0.75} & \best{0.56} \\
\paper, prompts, nominal        & 0.84 & 0.65 & 0.49 \\
\paper, prompts, one decision   & 0.80 & 0.66 & 0.48 \\
\bottomrule
\end{tabular}
\caption{\textbf{The 16 tasks under \bfmzero's released reward code.} The first column repeats \cref{tab:reward}.
Under the released code both the search and the score use that code, and \bfmzero's best latent is picked under it.
No randomization; --: not run.}
\label{tab:pubcode}
\end{table}

\paragraph{A newer \bfmzero.}
A newer checkpoint of \bfmzero does not close the gap (\cref{tab:bfmnew}). Its training code comes with a model
trained for 211.2 million steps; we infer its latents with its own reward inference, ten per task from different
buffer subsamples, which also gives it latents for the combination tasks it has none released for. On the 16 tasks it
scores below the released model (0.64 for the best of ten, against 0.69), and on the combination tasks it reaches 0.46
against 0.70 for \paper. It is ahead on the 2\,m/s run and the 1.2\,m/s walk with one hand high, and neither method
solves the crouched walk with both hands high. These rewards are rare in its replay buffer: except for running, at most
0.04\% of its states score above 0.5.

\begin{table}[t]
\centering
\footnotesize
\setlength{\tabcolsep}{4pt}
\begin{tabular}{@{}llcc@{}}
\toprule
Method & Latent & 16 rewards & Combination \\
\midrule
\bfmzero, released model & mean of 10 & 0.61 & -- \\
                         & best of 10 & 0.69 & -- \\
\bfmzero, newer model    & mean of 10 & 0.51 & 0.30 \\
                         & best of 10 & 0.64 & 0.46 \\
\midrule
\paper                   & --         & \best{0.89} & \best{0.70} \\
\bottomrule
\end{tabular}
\caption{\textbf{A newer \bfmzero checkpoint,} with latents from its own reward inference, under the protocol of
\cref{tab:reward}: Newton, 192 episodes per task, no randomization; the best of ten is picked per task on one start
set. The released model's rows repeat \cref{tab:reward}; --: no released latents.}
\label{tab:bfmnew}
\end{table}

\paragraph{Randomization.}
\Cref{tab:reward} runs every controller without randomization. With the randomization of training, the main row
scores 0.878 against 0.886, and no task drops by more than 0.024. Under the released code it drops from 0.68 to 0.52.

\paragraph{New tasks.}
The 13 tasks of \cref{sec:exp:reward} were written after the prompt set was fixed:
four velocity rewards $r_{\mathrm{loco}}$ the set has no prompt for (0.5\,m/s at 45 degrees, 0.4\,m/s at $-135$
degrees, 1.5\,m/s forward, and backward at 0.3\,m/s with the pelvis at 0.6--0.75\,m), two schedules that switch the reward every
2.5\,s (forward, left, backward, stand; and 0.3\,m/s, 1.2\,m/s, 0.7\,m/s with hands high, low stance), four points
2--3\,m away, rewarded by $\mathrm{stand}\cdot\mathrm{tol}_\ell(d; 0, 0.2, 4.0)$ of the distance $d$, and three headings
($\pm90$ and 180 degrees), rewarded by $\mathrm{stand}\cdot\mathrm{still}\cdot\mathrm{tol}_\ell(e; 0, 0.1, \pi)$ of the
heading error $e$.
For points and headings the search adds the predicted displacement and heading change to the current pose.
The search wins every group (\cref{tab:newtasks}); it reaches 99\% of the points, and prompts sampled at every
decision raise the headings reached from 63\% to 84\%. A single decision cannot follow a schedule or stop at a point.

\begin{table}[t]
\centering
\footnotesize
\setlength{\tabcolsep}{3pt}
\begin{tabular}{@{}lcccccc@{}}
\toprule
 & \multicolumn{4}{c}{Return} & \multicolumn{2}{c}{Reached [\%]} \\
\cmidrule(lr){2-5}\cmidrule(l){6-7}
Selection & Vel. & Sched. & Point & Head. & Point & Head. \\
\midrule
Nominal          & 0.84 & 0.79 & 0.89 & 0.87 & 98 & 25 \\
One decision     & 0.77 & 0.39 & 0.34 & 0.47 & 0 & 1 \\
\paper           & 0.89 & \best{0.91} & 0.91 & 0.92 & \best{99} & 63 \\
\paper, sampled  & \best{0.94} & 0.90 & \best{0.92} & \best{0.94} & \best{99} & \best{84} \\
\bottomrule
\end{tabular}
\caption{\textbf{New tasks,} written after the prompt set was fixed: 4 velocity rewards, 2 reward schedules, 4 points
and 3 headings. Reached: within 0.3\,m or 0.2\,rad over the last second, without a fall. Sampled: 544 prompts drawn
at every decision. With domain randomization, 192 episodes per task.}
\label{tab:newtasks}
\end{table}

\paragraph{Look-ahead.}
One second is the right window when the search decides again every 0.5\,s (\cref{tab:horizon}). Half a second is too
short to see a wrist reach its height; two and four seconds lose on tasks whose reward changes, because the model
predicts one prompt held for the whole window while the search replaces it after 0.5\,s. A longer window helps only a
search that decides once.

\begin{table}[t]
\centering
\small
\setlength{\tabcolsep}{4pt}
\begin{tabular}{@{}lcccc@{}}
\toprule
Window & Comb. & Sched. & Point & Head. \\
\midrule
0.5\,s & 0.58 & 0.88 & 0.90 & 0.88 \\
1\,s   & \best{0.67} & \best{0.89} & \best{0.91} & 0.91 \\
2\,s   & \best{0.67} & 0.85 & \best{0.91} & \best{0.92} \\
4\,s   & 0.66 & 0.67 & 0.85 & 0.75 \\
\midrule
1\,s, one decision & 0.61 & 0.39 & 0.34 & 0.47 \\
4\,s, one decision & 0.68 & 0.41 & 0.44 & 0.50 \\
\bottomrule
\end{tabular}
\caption{\textbf{Look-ahead window.} One execution model predicts a prompt held for 4\,s; the search scores the first
part of the prediction and decides every 0.5\,s unless stated. Combination tasks and the tasks of
\cref{tab:newtasks}, with domain randomization. The model has a third of the data of the main one.}
\label{tab:horizon}
\end{table}

\section{Transitions}
\label{sec:supp:graph}

Measured risk is stable across reruns: the per-edge row of \cref{tab:graph}, run three times on the same 512 queries,
gives 0.953, 0.936 and 0.939. The jumps were measured once, without randomization and with a hard switch; the queries
are evaluated with the randomization and noise of training and the 0.2\,s cross-fade, which lowers joint jerk by 8\%
overall and by 41\% in the 0.2\,s after a switch (463 paired queries).
The query of \cref{fig:chain} was chosen by a rule fixed before any episode was replayed: from the hard half, queries
whose reference stays upright on every frame and whose source and target clips belong to different categories; among
those, the 25 in which the direct switch fails and the plan succeeds with the same start and randomization, ordered by
feature distance. The figure shows the second; the first goes from standing idle to a running turn.

\section{A seat the controller never saw}
\label{sec:supp:scene}

\begin{figure*}[t]
\centering
\includegraphics[width=\linewidth, trim=0 0 0 128, clip]{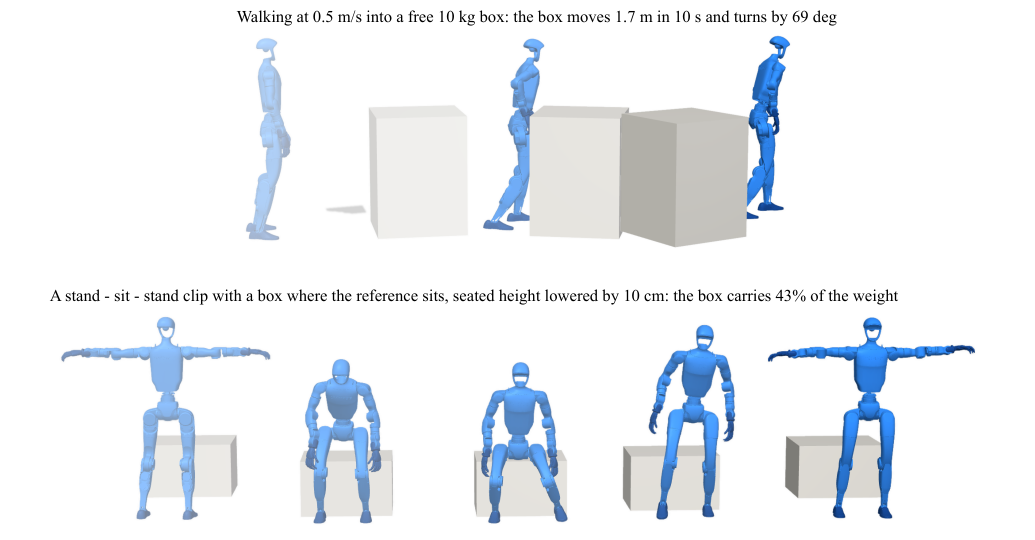}
\caption{\textbf{A seat the controller never saw.} A stand--sit--stand clip with a solid box where the reference sits
and the seated phase lowered by 10\,cm, poses laid out side by side; the box carries 43\% of the weight while seated.}
\label{fig:scene}
\end{figure*}

The controller is trained on flat ground and never observes an object, yet a seat placed under a sitting motion does
not destabilize it, and a small edit of the reference makes it sit. The seat's position is given, not perceived.

Twenty library clips show a person sitting down and standing up; they were recorded with a seat and are in the
training library without one. We place a fixed seat where the reference sits and run 16 randomization draws per clip,
320 episodes per condition (\cref{tab:seat}). A robot counts as seated when at least 30\% of its weight rests on the
seat for one second with the pelvis nearly still.
Tracking the unedited clip, the controller completes the motion with 0.6\% falls but rests only a fifth of its weight
on the seat, because training without a seat taught it to hold the seated pose on its legs. Lowering the seated phase
of the reference fixes this (\cref{tab:seatedit}): with the pelvis height and the torso and wrist keyframes lowered by
10\,cm, it sits down and stands up again in 58\% of the episodes on a slab at the reference height and 60\% on a
solid box, with 2\% and 11\% falls. Sparse torso goals do not: the controller walks to the goal and stays about 20\,cm
above it, since sparse goals in training almost never asked for a change of height.

\begin{table}[t]
\centering
\footnotesize
\setlength{\tabcolsep}{3.5pt}
\begin{tabular}{@{}lcccc@{}}
\toprule
Seat & Seated & Seated + stood & Fall & Seat load \\
\midrule
none                    & 0.00 & 0.00 & 0.000 & 0.00 \\
slab, 5\,cm low         & 0.00 & 0.00 & 0.006 & 0.05 \\
slab, reference height  & 0.14 & 0.14 & 0.006 & 0.20 \\
slab, 5\,cm high        & 0.44 & 0.44 & 0.016 & 0.30 \\
solid box               & 0.05 & 0.04 & 0.206 & 0.29 \\
\bottomrule
\end{tabular}
\caption{\textbf{A seat under stand--sit--stand clips,} unedited references, 320 episodes per row. Seated: at least
30\% of the weight on the seat for one second with the pelvis nearly still; seat load: mean share of the weight on the
seat during the seated phase.}
\label{tab:seat}
\end{table}

\begin{table}[t]
\centering
\footnotesize
\setlength{\tabcolsep}{3pt}
\begin{tabular}{@{}lcccc@{}}
\toprule
Prompt & Slab & Slab, 5\,cm high & Solid box & No seat \\
\midrule
Full reference          & 0.14 / 0.01 & 0.42 / 0.01 & 0.04 / 0.20 & 0.00 \\
\quad lowered 5\,cm     & 0.38 / 0.01 & 0.55 / 0.02 & 0.41 / 0.09 & 0.00 \\
\quad lowered 10\,cm    & \best{0.58} / 0.02 & 0.44 / 0.02 & \best{0.60} / 0.11 & 0.01 \\
\midrule
Torso goals only        & 0.00 / 0.15 & 0.00 / 0.11 & 0.00 / 0.94 & 0.07 \\
\quad lowered 5\,cm     & 0.00 / 0.17 & 0.00 / 0.08 & 0.00 / 0.95 & 0.04 \\
\quad lowered 10\,cm    & 0.00 / 0.18 & 0.01 / 0.13 & 0.00 / 0.93 & 0.08 \\
\bottomrule
\end{tabular}
\caption{\textbf{Six prompts for sitting:} share of episodes that are seated and then stand up again / share with a
fall; for no seat, the share with a fall. 320 episodes per cell, criteria of \cref{tab:seat}. Torso goals: one at the
reference's first seated frame and one at the end of the clip.}
\label{tab:seatedit}
\end{table}

\paragraph{Against \metatron.}
We run \metatron with the same clips, seats, starts and criteria, in MuJoCo, once with the seat hidden from its policy,
the information our controller has, and once shown through its scene input, which draws on a teacher trained with
objects. It receives two torso goals, since its tracking mode does not follow these clips in the released
configuration. Ours is the steadier one, whether \metatron sees the seat or not: with a slab ours falls in at most 2\%
of the episodes, \metatron in 15--50\% (\cref{tab:seatbase}). Shown the seat, \metatron sits more often than ours with
the unedited reference at the reference height and on the solid box. With the reference lowered by 10\,cm, ours sits
and stands up again in 0.58, 0.44 and 0.60 of the episodes on the three seats, against 0.35, 0.35 and 0.40 for
\metatron shown the seat, with fewer falls and without seeing it.

\begin{table}[t]
\centering
\footnotesize
\setlength{\tabcolsep}{3.5pt}
\begin{tabular}{@{}lccc@{}}
\toprule
 & & \multicolumn{2}{c}{\metatron} \\
\cmidrule(l){3-4}
Seat & \paper & hidden & shown \\
\midrule
none                    & 0.00 / 0.00 & 0.00 / 0.35 & -- \\
slab, 5\,cm low         & 0.00 / 0.01 & 0.05 / 0.45 & 0.15 / 0.20 \\
slab, reference height  & 0.14 / 0.01 & 0.00 / 0.50 & 0.35 / 0.15 \\
slab, 5\,cm high        & 0.44 / 0.02 & 0.35 / 0.25 & 0.35 / 0.25 \\
solid box               & 0.04 / 0.21 & 0.00 / 0.95 & 0.40 / 0.15 \\
\bottomrule
\end{tabular}
\caption{\textbf{Sitting, with \metatron:} seated and stood up again / fall, unedited references for ours, two torso
goals for \metatron. Ours: 320 episodes per row; \metatron: 20. A fall is a pelvis below 0.30\,m or a torso tilted
beyond 60 degrees, which also fires when \metatron bows deeply and stands up again.}
\label{tab:seatbase}
\end{table}

\section{Real robot}
\label{sec:supp:real}

We fine-tune the final controller for hardware deployment. Over 12{,}000 updates we add
the knee torque limit of 120\,N\,m, the motors' speed--torque curve, randomized torque and gains, a command delay of
0--30\,ms, 300\,N pushes in full-reference episodes and episodes that start fallen; 2{,}000 more updates add episodes
in which the robot is lifted by an overhead crane and set down. In simulation the variant keeps the prompt tests of
\cref{tab:metatron_full} and reaches 99.5\% of the reaching targets.
On the Unitree G1 the policy runs at 50\,Hz on the onboard Jetson Orin NX with ONNX Runtime on the CPU, 8.1\,ms per
step at the median and 14.1\,ms at the 99th percentile; motor commands go out at 500\,Hz. A joystick command is
answered by motion matching on the atlas every 0.1\,s (\cref{sec:supp:method}), and the controller tracks the matched
human motion.

\end{document}